\documentclass[11pt]{article}

\newif\ifsubmission
\submissiontrue

\PassOptionsToPackage{table}{xcolor}
\usepackage[final]{acl}

\makeatletter
\@ifpackageloaded{lineno}{%
  \@ifpackagelater{lineno}{2026/03/08}{}{%
    \@ifpackagelater{lineno}{2026/02/11}{%
      \RemoveFromHook{build/column/before}[lineno]%
      \AddToHook{build/column/after}[lineno]{%
        \setbox\@outputbox\vbox to\ht\@outputbox{%
          \boxmaxdepth\@maxdepth
          \protected@write\@auxout{}{%
            \string\def\string\@LN@column{\if@firstcolumn1\else2\fi}}%
          \unvbox\@outputbox}}%
    }{}}%
}{}
\makeatother

\usepackage{times}
\usepackage{latexsym}
\usepackage[T1]{fontenc}
\usepackage[utf8]{inputenc}
\usepackage{microtype}
\usepackage{inconsolata}
\usepackage{graphicx}
\usepackage{fancyhdr}

\newcommand{\headlogo}[2]{\smash{\includegraphics[height=#1]{#2}}}

\fancypagestyle{institutionfirst}{%
  \fancyhf{}%
  \fancyhead[L]{\headlogo{23pt}{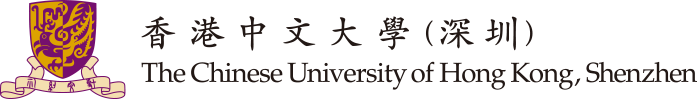}}%
  \fancyhead[R]{\headlogo{15pt}{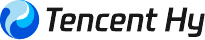}}%
}

\usepackage{amsmath,amssymb}
\usepackage{booktabs}
\usepackage{array}
\usepackage{colortbl}
\usepackage{pifont}
\usepackage{algorithm}
\usepackage[noend]{algpseudocode}
\usepackage{placeins}
\usepackage[most]{tcolorbox}
\usepackage{eso-pic}
\usepackage{enumitem}
\usepackage{environ}

\definecolor{softrose}{HTML}{B5476E}
\definecolor{memoteal}{HTML}{3F8E9A}
\definecolor{oursbg}{HTML}{E8EFF8}
\definecolor{oursbglt}{HTML}{F2F6FB}
\definecolor{groupbg}{HTML}{F0F1F4}

\makeatletter
\newsavebox\fit@box
\newdimen\fit@wa
\newdimen\fit@slope
\newcommand\fit@solve[2]{%
  \sbox\fit@box{\begin{tabular}{#2}\BODY\end{tabular}}%
  \fit@wa=\wd\fit@box
  {\advance\tabcolsep by 1pt
   \sbox\fit@box{\begin{tabular}{#2}\BODY\end{tabular}}%
   \global\fit@slope=\wd\fit@box}%
  \advance\fit@slope by -\fit@wa
  \dimen@=#1\relax
  \advance\dimen@ by -\fit@wa
  \ifdim\fit@slope>0.1pt
    \tabcolsep=\dimexpr\tabcolsep+\dimen@*65536/\fit@slope\relax
  \fi}
\NewEnviron{fittabular}[2]{%
  \fit@solve{#1}{#2}\fit@solve{#1}{#2}\fit@solve{#1}{#2}%
  \begin{tabular}{#2}\BODY\end{tabular}%
}
\makeatother

\newcolumntype{S}{>{\columncolor{oursbg}}c}
\newcolumntype{T}{>{\columncolor{oursbglt}}c}

\newcommand{\BaseShort}{\ensuremath{\text{Baseline}_{\text{short}}}}
\newcommand{\BaseFC}{\ensuremath{\text{Baseline}_{\text{FC}}}}
\newcommand{\SoftFC}{\ensuremath{\text{SOFT}_{\text{FC}}}}
\newcommand{\cmark}{\textcolor{green!50!black}{\ding{51}}}
\newcommand{\xmark}{\textcolor{red!65!black}{\ding{55}}}
\newcommand{\casenote}[1]{\,{\scriptsize\textcolor{black!50}{(#1)}}}
\newcommand{\gain}[1]{\,{\scriptsize(#1)}}
\newcommand{\hdr}[1]{{\bfseries\boldmath #1}}

\newtcolorbox{promptbox}{%
  breakable, enhanced, arc=2.5pt,
  colback=black!3, colframe=black!45, boxrule=0.5pt,
  left=7pt, right=7pt, top=6pt, bottom=6pt, boxsep=0pt,
  before skip=7pt plus 2pt minus 1pt, after skip=7pt plus 2pt minus 1pt,
  fontupper=\small,
}


\algrenewcommand\algorithmicrequire{\textbf{Input}}
\algrenewcommand\algorithmicensure{\textbf{Output}}

\ifsubmission
  
\else
  
  \AddToShipoutPictureFG{\AtPageUpperLeft{\put(0,-34){\makebox[\paperwidth][c]{%
    \sffamily\scriptsize\color{red}Draft. Red numbers and phrases are projected
    values, not experimental results. Replace them and set
    \textbackslash submissiontrue before submitting.}}}}
\fi

\title{Internalizing the Unspoken: Test-Time Self-Distillation\\
for Implicit Response Control in Speech Language Models}

\author{%
\begin{tabular}{c}
\textbf{Yuxiang Wang}\textsuperscript{\mdseries 1,2}\quad
\textbf{Kunyu Feng}\textsuperscript{\mdseries 1}\quad
\textbf{Haoning Xu}\textsuperscript{\mdseries 2}\quad
\textbf{Shengbo Cai}\textsuperscript{\mdseries 2}\\
\textbf{Yingda Shen}\textsuperscript{\mdseries 1}\quad
\textbf{Liqiang Zhang}\textsuperscript{\mdseries 2}\quad
\textbf{Zhizheng Wu}\textsuperscript{\mdseries 1,3,\textdagger}\\
\mdseries\textsuperscript{1}The Chinese University of Hong Kong, Shenzhen\\
\mdseries\textsuperscript{2}Tencent \quad
\textsuperscript{3}Amphion Technology Co., Ltd.\\
\mdseries\texttt{yuxiangwang1@link.cuhk.edu.cn}
\end{tabular}%
}

\begin{document}
\maketitle
\thispagestyle{institutionfirst}

\begingroup
\makeatletter
\renewcommand\@makefntext[1]{\noindent#1}
\makeatother
\def\thefootnote{}
\footnotetext{
\textsuperscript{\textdagger}Corresponding author.
}
\endgroup

\begin{abstract}
In a long spoken conversation, the right reply often depends on a state the user
never restates. Their emotion drifts, a calm voice turns pressed, or a preference
set dozens of turns earlier still holds. Speech language models usually reread
the whole dialogue at every turn, yet the cue fades as the history grows, most of
all when it lives in the voice. We propose \textbf{SOFT}
(\textbf{S}elf-distillation \textbf{O}f \textbf{F}ast-weights at
\textbf{T}est-time), which keeps this state in a small set of session weights. At
each turn, the frozen model reads the full history as a teacher, and a
short-window student with 0.08M to 0.13M fast weights learns to match it without
labels. The student writes its replies back into the dialogue, so later teachers
read a better history, and this loop lets SOFT surpass full-context decoding on
the same backbone. On two backbones, SOFT improves control of emotion, prosody,
and long-range preference over short- and full-context decoding under both LLM
judges and human raters,
and it keeps its lead when a simulated user reacts to its replies.
Verbatim recall is the exception, but adding the state to full-history decoding
raises exact-memory hits from 0.41 to 0.60. Our code is available at
\url{https://github.com/JensenYX/SOFT}.
\end{abstract}

\section{Introduction}
\begin{figure}[t]
  \centering
  \includegraphics[width=\columnwidth]{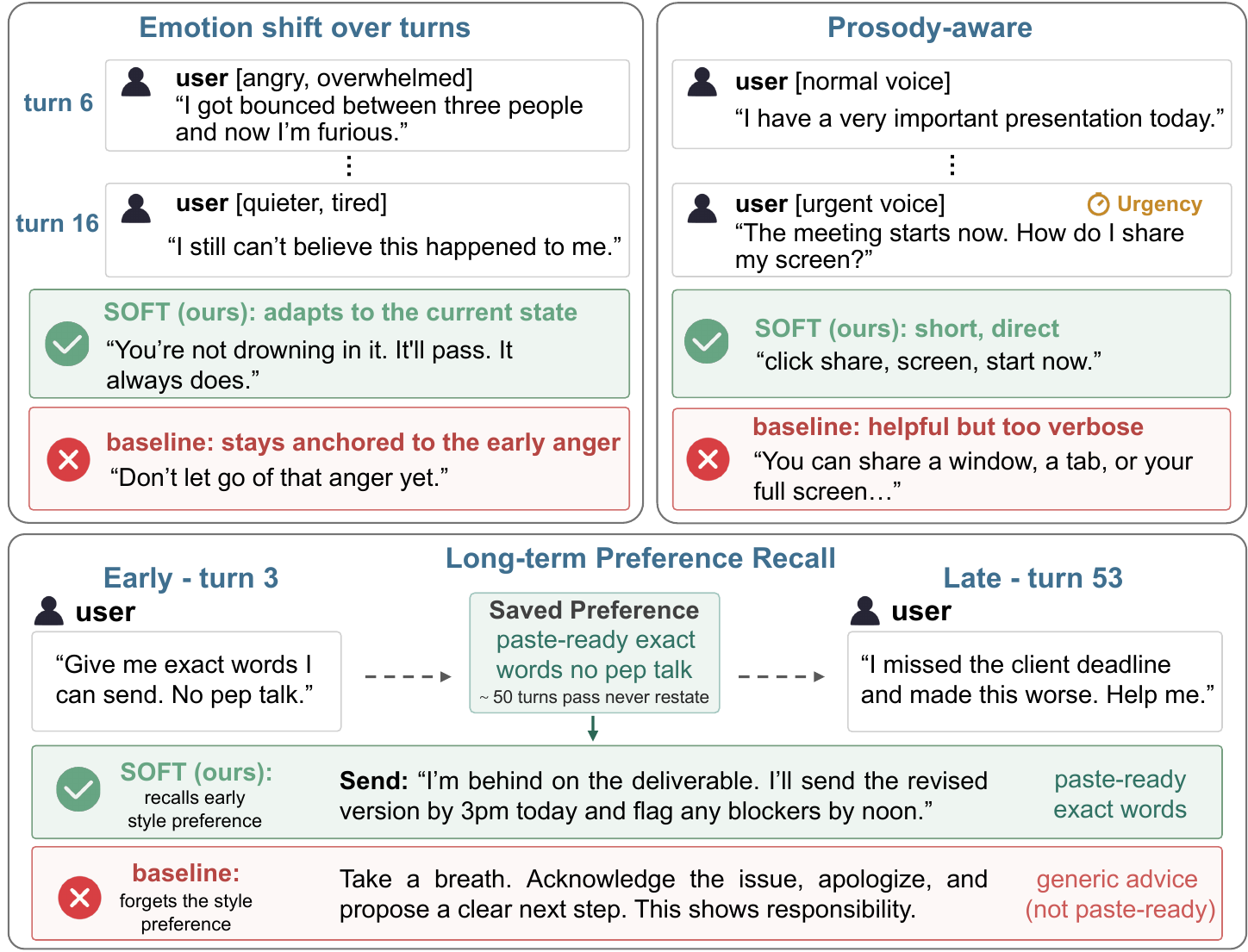}
  \caption{Three cases where the words underdetermine the reply, contrasting SOFT
  with a long-context baseline. The reply must track drifting affect (emotion),
  compress once a calm voice turns pressed (prosody), or reuse a preference set
  about 50 turns earlier (soft preference).}
  \label{fig:teaser}
\end{figure}

Speech language models (SLMs) now hold dialogues that run for many turns, as in
coaching or technical-support calls \citep{tian2025step,team2026qwen3,kong2026unified}.
Such a model is deployed as one frozen set of weights shared by every user, and
the only handle a user has on it is the spoken context. A more personal assistant
should instead keep learning the individual user as the conversation unfolds and
fold what it learns into how it answers \citep{tao2024selfevolution}. This requires a state the assistant keeps
for each user, made of cues the user never restates but still expects to be
followed. The state has two sources. One lives in the voice and keeps moving, as
the emotion drifts and the delivery turns from calm to pressed
\citep{ao2024sdeval,wang2026voxprivacy,wang2026humdial}. The other was said once,
early, and stays in force, like an instruction about how the user wants to be
helped. Neither can be read off the latest turn, so both must be
carried across the conversation (Figure~\ref{fig:teaser}, Appendix~\ref{app:cases}).

Where should an SLM keep such a state? One option is to ask the user to say
how they want to be answered, as in ``Please keep it brief.'' But a caller who
starts to sound hurried may never put that change into words. Another option is
to let the model listen to the entire conversation again. Even with the earlier
turns in view, models struggle to recall what was said in a long dialogue
\citep{liu2024lostmiddle} and can lose track of how the user's voice has changed
\citep{wang2026voxprivacy,wu2026speecheq}. A text memory can preserve an
instruction such as ``no pep talk'' verbatim. A note that a caller sounds angry,
however, says little about whether the anger is building or subsiding.

All of these routes leave the state in the context. We ask whether a better place
is inside the model, in a small set of weights refreshed every turn to hold how
this user should be answered. The model can supervise these weights itself: its
prediction from the full history differs from its prediction on a short window,
and closing that gap without labels or rewards forces the short-window model to
store what the earlier turns contribute. This combines self-distillation
\citep{zhang2019byot} with test-time training
\citep{sun2024ttt,akyurek2025ttt,hu2025tlm}, and carrying the weights across
turns builds a session memory.

\begin{figure*}[t]
  \centering
  \includegraphics[width=\textwidth]{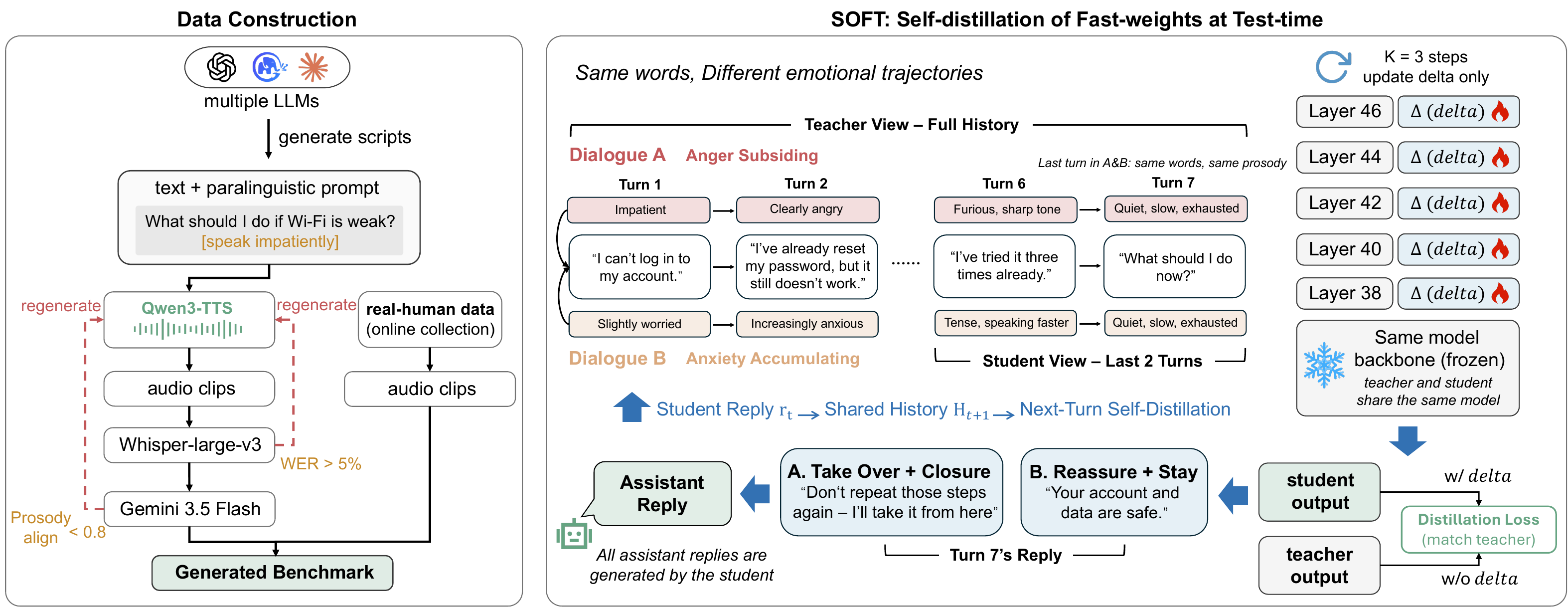}
  \caption{Overview of SOFT. The left panel shows data construction, where LLMs
  script dialogues that pair each user text with a paralinguistic prompt, TTS
  voices most turns, and WER and prosody gates filter the clips, while a real
  user-SLM subset is kept as spoken. The right panel shows the per-turn adaptation
  on two dialogues that end with the same words and prosody but follow different
  emotional trajectories. The full-history teacher sees the whole arc, and a
  symmetric-KL update (Eq.~\ref{eq:kl}) distills it into about 82K fast weights,
  so the short-window student takes over in A but reassures in B and writes each
  reply back into the history. The student view is drawn with two turns for space,
  whereas the window holds the current turn and the two before it.}
  \label{fig:main}
\end{figure*}

We instantiate this for SLMs as \textbf{SOFT} (\textbf{S}elf-distillation
\textbf{O}f \textbf{F}ast-weights at \textbf{T}est-time). At each turn, a
long-context teacher pass of the frozen model supplies a target for a
short-context student that owns a small set of session fast weights. A few
gradient steps move the student toward the teacher, and the fast weights, carried
across turns with decay, accumulate into the session state. The student also
shapes what it learns from. Its reply is written back into the dialogue, so the
next teacher conditions on a trajectory the student produced. Because these
replies track the user better than a plain full-context run, every turn hands the
next a sharper target, a self-reinforcing loop that can carry SOFT past the
full-context decoding it distills from.

On two SLM backbones, SOFT controls the text reply to spoken input better than
both a short recent window and the complete history. On soft preference it scores
2.80 Overall and 2.84 Control out of 5, against 1.97 and 1.95 for full context.
The Control advantage holds in all 24 comparisons in Table~\ref{tab:main}, whether LLM judges
read the state label or human raters infer it from the user audio, and on
synthetic and real speech alike.
It also holds when a simulated user reacts to each method's replies and on a
backbone without the paralinguistic processing SOFT otherwise relies on.
Verbatim recall marks the boundary. When the user asks for an exact label,
full context beats SOFT. Yet \SoftFC{}, which combines the learned state with
full-history decoding, recovers the label more often than full context alone.
We make three contributions:
\begin{itemize}[leftmargin=*,itemsep=1pt,topsep=2pt]
\item SOFT, to our knowledge the first method that keeps a voice-driven response
policy in a frozen SLM's weights via live full-to-short self-distillation as
the student writes the dialogue.
\item Evidence on two backbones that SOFT controls emotion, prosody, and
long-range preference better than short- and full-context decoding under LLM
judges, human raters, and simulated users, and better than text memories when
the state lives in the voice.
\item An analysis that separates what the fast weights add with the history fixed
from what SOFT's own history adds with the decoder fixed, explaining how SOFT
surpasses its teacher.
\end{itemize}

\section{Related Work}
\paragraph{Conversational state in speech language models.}
SLMs usually receive the earlier conversation as context, either the full history
or a part of it chosen by retrieval \citep{lewis2020rag} or kept in an agent's
text memory \citep{packer2023memgpt}. Recurrent and compressive memories
\citep{bulatov2022rmt,munkhdalai2024infini} and learned compressors
\citep{chevalier2023autocompressors} fold the past into an internal state but must
be trained into the backbone, whereas SOFT keeps it frozen. Paralinguistic state
is the hard case: strong SLMs underuse cues beyond the transcript and lose
emotional state across turns
\citep{wang2026voxprivacy,yan2025urobench,wang2026humdial,wang2026voxsafebench,zhou2025echomind},
paralinguistic accuracy and instructed style degrade with length
\citep{wu2026speecheq,lin2026style}, and long prompts receive uneven attention
\citep{liu2024lostmiddle}.

\paragraph{Test-time training and context-to-parameter memory.}
Test-time training uses the test input itself to adapt a model without labels
\citep{sun2020testtime}. In language models, prior work updates hidden states
\citep{sun2024ttt}, fine-tunes the model for a single problem
\citep{akyurek2025ttt} or on retrieved neighbors \citep{hardt2024nearest}, and
learns from streams of unlabeled text \citep{hu2025tlm}. Self-distillation lets
the model supply its own targets \citep{zhang2019byot}. Fast weights
\citep{ba2016fastweights} and neural memories written by gradient descent
\citep{behrouz2025titans} let the effects of an update persist across inputs.

Closest to SOFT are methods that move context into parameters. Context distillation trains a
model to match its prompted behavior without the prompt \citep{snell2022context},
InfiniteICL chains it via a model-generated transfer set
\citep{cao2025infiniteicl}, and Temp-LoRA and SlowFast-VGen fit temporary LoRAs
on generated text or video \citep{wang2024templora,hong2025slowfast}. TTCD
\citep{wang2026ttcd} also guides a short-window student's fast weights with a
long-window teacher, but pre-trains or continually pre-trains text MLP weights on
a chunk-wise hidden-state loss over fixed streams for long-context retrieval.
SOFT differs in three ways: it runs at deployment on a frozen SLM to store a
voice-driven response policy rather than verbalizable content
\citep{meng2022rome}, it minimizes the per-turn symmetric KL between live
full-history and short-window passes rather than reconstruction or synthetic-set
losses, and its teacher reads replies written by the adapted student rather than
a fixed stream, letting SOFT surpass its teacher. In speech, prior work maps
paralinguistics offline \citep{wang2026parabridge}, adds emotion-recognition
memory \citep{chen2026titanslayer}, or adapts to acoustic shift
\citep{wu2026slmtta}, and none learns a session response policy in SLM weights.

\section{Method}
We define the task and the benchmark, the compared methods, and the two parts of
SOFT.

\subsection{Setting and Benchmark}
\label{sec:setting}
\paragraph{Setting.}
A session is a sequence of spoken user turns $u_1,\dots,u_T$. At turn $t$ a method
replies in text with $a_t$ given its own history $H_t=(u_1,a_1,\dots,a_{t-1},u_t)$,
so histories differ across methods even on the same session. The backbone
$f_\Theta$ stays frozen. SOFT assumes that the backbone already reacts to a
paralinguistic cue within a single turn, since its teacher can only demonstrate
behavior the model has. We meet this with ParaBridge-processed backbones
\citep{wang2026parabridge} and test SOFT without it in Section~\ref{sec:beyond}.

\paragraph{Families.}
The state is easy to perceive on the turn where it appears but hard to keep
across many turns. Three implicit-state families separate where it comes from
(Table~\ref{tab:data}). In emotion and prosody it lives in the voice and evolves,
as affect drifts or urgency rises while the words stay neutral and polite. In
soft preference it is a verbal instruction given once early and never restated.
The first two families thus test acoustic state, and the third tests long-range
instruction following. A fourth family, exact memory, is the opposite case. Its
label, card field, or fixed phrase must be reproduced word for word, which a
compact state cannot do, so it marks where compression stops helping.

\begin{table}[t]
  \centering
  \small
  \setlength{\tabcolsep}{3.4pt}
  \setlength{\aboverulesep}{0pt}\setlength{\belowrulesep}{0pt}
  \renewcommand{\arraystretch}{1.2}
  \begin{fittabular}{\linewidth}{@{}llccc@{}}
    \toprule
    \hdr{Family} & \hdr{Cue} & \hdr{Turns} & \hdr{Sessions} & \hdr{Scored} \\
    \midrule
    Emotion    & voice         & 18     & 100 / 20 & 47 / 12 \\
    Prosody    & voice         & 18     & 100 / 20 & 174 / 44 \\
    Soft pref. & instruction   & 64     & 100 / 20 & 43 / 11 \\
    Exact mem. & verbatim span & 17--36 & 100 / --\, & 100 / --\, \\
    \bottomrule
  \end{fittabular}
  \caption{Benchmark families, with sessions and scored turns given as TTS / real
  user-SLM (Appendix~\ref{app:bench}).}
  \label{tab:data}
\end{table}

\paragraph{Scored turns.}
Before any method runs, each script designates the turns where the state is
testable: the turn after affect shifts for emotion, every pressed-voice turn for
prosody, and one late turn governed by the early instruction for soft preference.
We keep a designated turn only if the user's clip passes the audio checks below.
Selection therefore never depends on a generated reply, and all methods are
scored on the same turns. Of the 100 TTS sessions per family, 47 emotion and
43 soft-preference sessions contribute one scored turn each. A hurried caller
can stay pressed for several turns, so 91 prosody sessions contribute 174
scored turns. In the real subset, we keep a turn only when annotators can
verify the user's state.

\paragraph{Construction.}
Synthetic sessions supply scale and controlled labels (Figure~\ref{fig:main},
left). GPT-5.5, GLM-5.2, and Claude Opus 4.8 script the dialogues, pairing each
user utterance with a delivery instruction. For example, the script pairs
``What should I do if Wi-Fi is weak?'' with ``speak impatiently.'' Qwen3-TTS
voices most turns \citep{hu2026qwen3}. We regenerate or drop a clip if
Whisper-large-v3 \citep{radford2023robust} reports a word error rate above 5\%
or Gemini-3.5-Flash scores its prosody alignment with the intended label below
0.8. Twenty spontaneous conversations per implicit-state family between real
users and a speech assistant preserve the variation in voices and delivery that
TTS tends to smooth over (Appendix~\ref{app:bench}). We fixed the method
constants once on pilot sessions outside the benchmark and used them across
families and backbones.

\subsection{Compared Methods}
\label{sec:methods}
Methods differ in how much history the decoder reads and in whether a carried
state $\phi_t$, learned from the model's own long-context behavior, nudges the
forward pass. The decoder reads either a short window of the current turn and the
two turns before it or the full history, and every method writes its own replies
back into the dialogue, as a deployed assistant would. \BaseShort{} reads the short
window without a state, and \BaseFC{}, the standard strong baseline, decodes from
the full history without one. SOFT runs one full-history teacher pass and three
gradient steps, then decodes from the short window with $\phi_t$, and \SoftFC{}
keeps the state but decodes from the full history. Memo is a text-memory baseline
built on \BaseFC{}. Because a transcript drops delivery, the backbone listens to
each user turn and writes a short note on its affect, urgency, style, stable
preference, and constraints, and Memo, the most direct text counterpart to SOFT,
decodes from this annotated transcript. Section~\ref{sec:memory}
adds retrieval, summary, oracle-note, and test-time-training alternatives.

\subsection{Fast-Weight Parameterization}
The state must be small enough for a few-step update every turn, yet expressive
enough to redirect the reply. We use a LoRA-style adapter \citep{hu2021lora} on a
late but not final band of layers, where representations are more abstract
\citep{tenney2019bert,geva2021transformer,belrose2023tuned}, namely
$\mathcal{L}=\{38,40,42,44,46\}$ of the 48-block decoder, so later blocks can still
refine each correction. With $\Theta$ frozen we learn only
\begin{equation}
\phi_t = \bigl\{A_{\ell,t},\, B_{\ell,t}\bigr\}_{\ell\in\mathcal{L}},
\label{eq:state}
\end{equation}
a down-projection $A_{\ell,t}\in\mathbb{R}^{d\times r}$ and an up-projection
$B_{\ell,t}\in\mathbb{R}^{r\times d}$ per layer, with $d{=}2048$ and $r{=}4$,
initialized as $A_{\ell}\sim\mathcal{N}(0,\sigma^2)$ with $\sigma{=}10^{-4}$ and
$B_{\ell}{=}0$ so the initial correction is zero. At block $\ell$ we correct the
output hidden state $h_\ell$, cap the norm so it cannot overwhelm the frozen
computation, and add it back,
\begin{align}
u_{\ell,t}     &\;=\; h_\ell\,A_{\ell,t}\,B_{\ell,t}, \label{eq:residual}\\
\alpha_{\ell,t}&\;=\; \min\!\Bigl(1,\; c\big/(\Vert u_{\ell,t}\Vert_2+\epsilon)\Bigr), \label{eq:clip}\\
\tilde h_\ell  &\;=\; h_\ell \;+\; \alpha_{\ell,t}\,u_{\ell,t}, \label{eq:apply}
\end{align}
where the norm is taken per token, so the cap does not depend on context
length, and $\epsilon{=}10^{-6}$. This gives $|\phi|=81{,}920$ parameters,
five orders of magnitude fewer than the backbone, with cap $c{=}1.5$, and the
second backbone uses the proportionally placed band of Appendix~\ref{app:impl}.

\subsection{Turn-Level Self-Distillation}
The update makes the short-window student behave as the model would with the
whole history in view (Figure~\ref{fig:main}, right). The teacher is one forward
pass over the full history without fast weights, $z_t^T=f_\Theta(C_t^T)$, read for
its logits only, and it never decodes a reply. The student reads the short window
with the fast weights, $z_t^S(\phi)=f_{\Theta,\phi}(C_t^S)$. Both contexts end at
the current user turn, so neither contains the reply, which the adapted student
decodes after the update. Since teacher and student are the same frozen model and
$C_t^T$ holds the model's own earlier replies, this is label-free
self-distillation. The short window is a suffix of the full history, so we align
the two passes on their $m$ shared positions (Appendix~\ref{app:impl}) and pull the
student's next-token distribution toward the teacher's by minimizing over $\phi$ a
symmetric KL,
\begin{equation}
\mathcal{J}_t
= \beta\, \mathrm{KL}(p_T \Vert p_S)
+ (1{-}\beta)\, \mathrm{KL}(p_S \Vert p_T),
\label{eq:kl}
\end{equation}
with teacher and student softmax $p_T$ and $p_S$ at temperature $\tau{=}1.2$,
mixing weight $\beta{=}0.5$, and the usual $\tau^2$ scaling of the loss.

Although the loss weights all $m$ positions equally, its gradient does not.
Teacher and student read the same window and differ only in the earlier history,
so on the user and audio positions they already largely agree, and the gradient
concentrates where the omitted history moves the prediction, at the assistant
turns and the slot of the first reply token. These positions hold 36\% of the
tokens but receive 73\% of the gradient norm (Appendix~\ref{app:mech}). To match
the teacher there from the short window alone, $\phi_t$ must encode the missing
long-range state, such as the cooling emotional arc, the rising urgency, or the
early preference. The update is thus a context distillation
\citep{snell2022context} that compresses the history into $\phi_t$ and focuses on
what the history changes about the reply.

Carrying the state turns a per-turn fit into session memory. We initialize
each turn with a decayed copy of the previous turn's fast weights and
gradually reduce the step size over the session:
\begin{equation}
\phi_t^{(0)} \;=\; \rho\,\phi_{t-1}^{(K)},
\qquad
\eta_t \;=\; \eta_0\,\gamma^{\,t-1},
\label{eq:carry}
\end{equation}
where $\rho{=}0.85$ per LoRA factor (so $A_{\ell,t}B_{\ell,t}$ decays by
$\rho^2{\approx}0.72$), $\eta_0{=}2\times10^{-3}$, and $\gamma{=}0.92$. Each turn
runs $K{=}3$ Adam steps on Eq.~\eqref{eq:kl}, resetting the optimizer state so that
only $\phi$ carries over, and then greedily decodes from the updated student. No
labels enter the update. \SoftFC{} decodes from $C_t^T$ instead
(Algorithm~\ref{alg:soft} in Appendix~\ref{app:impl}).

\section{Experiments}
We compare the five methods on two backbones. We then test SOFT with interactive
users and without ParaBridge, compare it with stronger memory baselines, and
ablate its components.

\subsection{Setup}
\paragraph{Backbones.}
Qwen3-Omni-Thinking \citep{qwen3omni2025} is our primary backbone and
MiMo-Audio-Thinking \citep{xiaomi2025mimoaudio} the replication. Both use
ParaBridge so that they can act on a paralinguistic cue within a single turn.
The question for SOFT is whether they can sustain that behavior as the
conversation grows.

\paragraph{Metrics.}
A detailed walkthrough can be correct and still be the wrong answer for a
caller in a hurry. To separate these judgments, we score each reply from 1 to 5
on two calibrated axes \citep{zheng2023judging,liu2023geval}. \emph{Overall}
rates general reply quality. \emph{Control} rates how well the reply matches
the user's emotion, compresses under urgency, or follows an early preference.
DeepSeek-V4-Flash \citep{xu2026deepseek} and Gemini-3.5-Flash read the dialogue
text plus the ground-truth state, since a text judge cannot hear the voice.
Three human raters score the same anonymized replies without a state label,
listening to the user's clip instead. Inter-rater agreement is $0.78$ by ICC
and $0.72$ by Krippendorff's $\alpha$ (Appendix~\ref{app:judge}).
Exact memory uses a rule-based hit rate. If an earlier turn sets the case ID
``QX-4417'', only a reply that reproduces ``QX-4417'' exactly counts as a hit.

\paragraph{Which evidence supports what.}
Table~\ref{tab:main} includes both LLM judges and label-free human ratings.
Section~\ref{sec:analysis} uses DeepSeek and the label-free prosody swap.
Appendix~\ref{app:blind} reports blind pairwise judgments and turn-level sign tests.

\begin{table*}[t]
  \centering
  \fontsize{8.5}{10}\selectfont
  \setlength{\tabcolsep}{3.1pt}
  \setlength{\aboverulesep}{0pt}\setlength{\belowrulesep}{0pt}
  \renewcommand{\arraystretch}{1.28}
  \begin{fittabular}{\linewidth}{l cccST !{\hspace{4pt}} cccST}
    \toprule
    & \multicolumn{5}{c}{\hdr{Qwen3-Omni-Thinking}} & \multicolumn{5}{c}{\hdr{MiMo-Audio-Thinking}} \\
    \cmidrule(lr){2-6}\cmidrule(l){7-11}
    \hdr{Evaluator} & Short & Full & Memo & SOFT & \SoftFC{} & Short & Full & Memo & SOFT & \SoftFC{} \\
    \midrule
    \rowcolor{groupbg}\multicolumn{11}{l}{\textit{Emotion}} \\
    DeepSeek    & 3.46/3.02 & 3.22/3.27 & 3.45/3.31 & \textbf{3.51/3.59} & 3.44/3.40 & 2.30/2.22 & 2.20/2.13 & \textbf{2.46}/2.15 & 2.43/2.28 & 2.37/\textbf{2.31} \\
    Gemini      & 3.39/3.18 & 3.36/3.19 & 3.34/3.23 & 3.43/\textbf{3.47} & \textbf{3.44}/3.41 & 2.35/1.98 & 2.19/2.07 & \textbf{2.52}/2.20 & 2.36/\textbf{2.24} & 2.36/2.17 \\
    Human       & 3.63/3.31 & 3.47/3.43 & 3.30/3.35 & \textbf{3.72}/3.64 & 3.66/\textbf{3.69} & 2.47/2.23 & 2.41/2.29 & 2.32/2.01 & 2.54/2.38 & \textbf{2.59/2.44} \\
    Human, real & 3.12/2.89 & 3.25/3.01 & 3.17/3.26 & \textbf{3.53/3.68} & 3.44/3.60 & 2.29/1.94 & 2.17/2.08 & 2.43/\textbf{2.36} & 2.40/2.25 & \textbf{2.51}/2.31 \\
    \rowcolor{groupbg}\multicolumn{11}{l}{\textit{Prosody}} \\
    DeepSeek    & 3.57/3.56 & 3.60/3.85 & 3.81/3.55 & 3.76/3.93 & \textbf{3.92/4.10} & 2.41/2.49 & 2.42/2.67 & 2.38/2.25 & 2.59/\textbf{2.76} & \textbf{2.66}/2.71 \\
    Gemini      & 3.51/3.59 & 3.72/3.72 & 3.70/3.45 & \textbf{3.77}/3.87 & 3.74/\textbf{3.99} & 2.30/2.43 & 2.33/2.51 & 2.47/2.31 & 2.53/2.64 & \textbf{2.61/2.73} \\
    Human       & 3.44/3.53 & 3.56/3.64 & 3.67/3.63 & 3.63/\textbf{3.86} & \textbf{3.79}/3.83 & 2.29/2.36 & 2.41/2.48 & \textbf{2.55}/2.17 & 2.51/2.61 & 2.47/\textbf{2.64} \\
    Human, real & 3.67/3.52 & 3.42/3.68 & 3.89/3.55 & \textbf{4.05}/3.89 & 3.92/\textbf{3.94} & 2.53/2.77 & 2.61/2.69 & 2.48/2.80 & \textbf{2.62}/2.95 & 2.56/\textbf{3.03} \\
    \rowcolor{groupbg}\multicolumn{11}{l}{\textit{Soft preference}} \\
    DeepSeek    & 2.15/1.98 & 1.97/1.95 & 2.72/\textbf{2.97} & \textbf{2.80}/2.84 & 2.65/2.81 & \textbf{1.71}/1.31 & 1.29/1.43 & 1.58/\textbf{1.77} & 1.63/1.62 & 1.66/1.73 \\
    Gemini      & 2.09/1.64 & 1.97/1.86 & 2.60/2.66 & \textbf{2.73}/2.69 & 2.66/\textbf{2.76} & 1.36/1.09 & 1.23/1.17 & 1.43/\textbf{1.64} & \textbf{1.57}/1.51 & 1.55/1.56 \\
    Human       & 2.37/1.94 & 2.19/2.14 & 2.88/2.96 & \textbf{2.97/3.04} & 2.84/2.79 & 1.56/1.28 & 1.46/1.39 & 1.80/1.55 & 1.76/\textbf{1.79} & \textbf{1.82}/1.71 \\
    Human, real & 2.20/1.74 & 2.35/2.33 & 2.79/2.82 & \textbf{3.02/3.12} & 2.86/3.03 & 1.68/1.30 & 1.59/1.61 & 1.95/1.83 & 2.08/1.88 & \textbf{2.21/1.98} \\
    \rowcolor{groupbg}\multicolumn{11}{l}{\textit{Exact memory, hit rate}} \\
    Rule-based  & 0.00 & 0.41 & 0.48 & 0.13 & \textbf{0.60} & 0.00 & 0.29 & 0.35 & 0.05 & \textbf{0.37} \\
    \bottomrule
  \end{fittabular}
  \caption{Main results. Implicit-state cells give Overall\,/\,Control on a
  calibrated scale from 1 to 5, and exact memory a rule-based hit rate (higher is
  better). DeepSeek and Gemini are LLM judges that read the ground-truth state, and
  Human denotes three raters who hear the user audio without any label, on TTS or
  on real user-SLM speech. Short and Full are \BaseShort{} and \BaseFC{}. Bold
  marks the best value per row, metric, and backbone.}
  \label{tab:main}
\end{table*}

\subsection{Main Results}
SOFT improved control over both context baselines (Table~\ref{tab:main}). On the
primary backbone, averaging the displayed scores across the three TTS evaluators
gives Control gains over full context of +0.27 on emotion, +0.15 on prosody, and
+0.87 on soft preference, with larger gains over the short window. The gain over
full context was larger for Control than for Overall in all three families.
On the pressed-voice turns scored for prosody, Control rose by 0.15 points
and Overall by 0.09.

MiMo-Audio-Thinking showed the same ordering on Control. Averaging the
displayed Control scores gives gains of +0.14, +0.12, and +0.31 over full
context, replicating the ordering rather than the effect size. This fits the
mechanism. SOFT carries behavior that the backbone already shows on a single-turn
cue, so a backbone with weaker single-turn behavior gives it less to carry, which
Section~\ref{sec:beyond} tests directly.

Human ratings show that the gains are not an artifact of automatic scoring. The
judges see the ground-truth state and could favor SOFT for reasons unrelated to
the voice, but the raters see no label and judge from the audio. On every human row, on both
backbones and both kinds of speech, SOFT kept its Control lead over both context
baselines. The prosody-swap probe of
Section~\ref{sec:probes} shows more directly that SOFT follows the voice.

Exact memory shows that full context and fast weights cover opposite failures. A
small state cannot hold arbitrary strings, so SOFT trailed full context (0.13
against 0.41 on the primary backbone). Full context does hold the span, but spread
over a long prompt it often rewrites or drops it. Here the teacher reads the span
and assigns it high probability, so the state absorbs a pull toward the span that
it cannot spell out from a short window. Laid over full-history decoding, which
supplies the tokens, this pull makes the decoder reuse the span rather than reword
it, and \SoftFC{} reaches 0.60 against 0.41 and 0.37 against 0.29 on the two
backbones.

\subsection{Beyond Replay and ParaBridge}
\label{sec:beyond}
Replaying fixed user turns leaves a gap, since a later turn was written in
response to a reply the evaluated method never produced. We close the loop with a
simulated user. For 30 emotion and 30 prosody sessions, an LLM that is not one of
our judges reads the session's persona, goal, and scripted per-turn state together
with the method's own replies and writes the next user turn, which Qwen3-TTS
voices under the scripted delivery and the same gates check
(Appendix~\ref{app:interactive}). The designated turns stay fixed by the script,
so both methods are scored on the same turns.
SOFT keeps its lead when the user reacts (Table~\ref{tab:beyond}), with
+0.32 and +0.21 Control over full context against +0.22 and
+0.15 under replay on the same sessions, as a reply that misses the user's
state makes the next turn harder and costs the baseline a little more.

\begin{table}[t]
  \centering
  \small
  \setlength{\tabcolsep}{4pt}
  \setlength{\aboverulesep}{0pt}\setlength{\belowrulesep}{0pt}
  \renewcommand{\arraystretch}{1.2}
  \begin{fittabular}{\linewidth}{lccc}
    \toprule
    & \hdr{Emotion} & \hdr{Prosody} & \hdr{Soft pref.} \\
    \midrule
    \rowcolor{groupbg}\multicolumn{4}{l}{\textit{ParaBridge backbone, replayed users}} \\
    Full & 3.33 & 3.78 & 1.93 \\
    \rowcolor{oursbg} SOFT & 3.55\gain{+0.22} & 3.93\gain{+0.15} & 2.83\gain{+0.90} \\
    \rowcolor{groupbg}\multicolumn{4}{l}{\textit{ParaBridge backbone, simulated users react}} \\
    Full & 3.20 & 3.72 & -- \\
    \rowcolor{oursbg} SOFT & 3.52\gain{+0.32} & 3.93\gain{+0.21} & -- \\
    \rowcolor{groupbg}\multicolumn{4}{l}{\textit{Original backbone without ParaBridge, replayed users}} \\
    Full & 2.85 & 3.31 & 1.83 \\
    \rowcolor{oursbg} SOFT & 3.02\gain{+0.17} & 3.40\gain{+0.09} & 2.63\gain{+0.80} \\
    \bottomrule
  \end{fittabular}
  \caption{Control with interactive users and without ParaBridge (DeepSeek judge,
  Qwen3-Omni-Thinking) on the same 30 emotion, 30 prosody, and 15 soft-preference
  sessions. Gains in parentheses use the displayed scores. Simulated users react
  to each method's own replies (Appendix~\ref{app:interactive}).}
  \label{tab:beyond}
\end{table}

To isolate what SOFT adds without ParaBridge, we rerun full context and SOFT on
the raw Qwen3-Omni-Thinking checkpoint with every constant unchanged
(Appendix~\ref{app:noparabridge}). Both score lower because the raw model reacts
less to delivery, yet SOFT still raises Control on all three families (+0.17,
+0.09, and +0.80), retaining over half its gain on voice cues and nearly all of
it on verbal preference. ParaBridge makes the model react to the cue, and SOFT
carries that reaction across turns.

\subsection{Stronger Memories and Ablations}
\label{sec:memory}
\begin{figure}[t]
  \centering
  \includegraphics[width=\columnwidth]{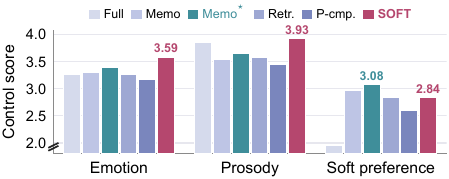}
  \caption{Control of stronger memory baselines on the primary backbone, scored by
  the DeepSeek judge. SOFT (\textcolor{softrose}{rose}) leads on emotion and
  prosody, while the oracle-label record Memo$^\star$ (\textcolor{memoteal}{teal})
  edges ahead on soft preference, whose cue is verbal.}
  \label{fig:memory}
\end{figure}

Text memories are competitive when the state can be written down. Memo rivaled
SOFT on soft-preference Control and reached 0.48 on exact memory, where copying a
span from a transcript is easier than recovering it from audio. On prosody,
however, a written note about urgency does not reproduce the delivery-borne
policy, and Memo trailed SOFT on Control (3.55 against 3.93) at comparable
Overall. Figure~\ref{fig:memory} adds retrieval of the most relevant earlier turns
(Retr.), a periodic model-written summary (P-cmp.), and an oracle note that holds
the ground-truth label (Memo$^\star$), all on the same backbone
(Appendix~\ref{app:alt}). SOFT still led the best text memory by +0.19 on emotion
and +0.28 on prosody, while Memo$^\star$ edged ahead on verbal soft preference
(3.08 against 2.84).

\begin{table}[t]
  \centering
  \small
  \setlength{\tabcolsep}{4pt}
  \setlength{\aboverulesep}{0pt}\setlength{\belowrulesep}{0pt}
  \renewcommand{\arraystretch}{1.18}
  \begin{fittabular}{\linewidth}{lcc}
    \toprule
    \hdr{Variant} & \hdr{Overall} & \hdr{Control} \\
    \midrule
    \rowcolor{oursbg} \textbf{SOFT} & \textbf{3.36} & \textbf{3.45} \\
    \rowcolor{groupbg}\multicolumn{3}{l}{\textit{Weaker variants of SOFT}} \\
    Update every 4 turns             & 3.21 & 3.27 \\
    One inner step ($K{=}1$)         & 3.13 & 3.16 \\
    Current turn only, no window     & 3.14 & 3.01 \\
    State as its own text summary    & 3.17 & 2.89 \\
    Single layer, 1/5 of parameters  & 3.11 & 2.76 \\
    \rowcolor{groupbg}\multicolumn{3}{l}{\textit{Other objective, same fast weights and budget}} \\
    Entropy minimization             & 3.09 & 2.83 \\
    Next-token loss, Temp-LoRA style & 3.13 & 2.94 \\
    TTT on nearest neighbors         & 3.18 & 3.06 \\
    \rowcolor{groupbg}\multicolumn{3}{l}{\textit{Same budget spent on decoding}} \\
    Full-context self-refinement     & 3.27 & 3.16 \\
    \bottomrule
  \end{fittabular}
  \caption{Ablations and compute-matched alternatives (primary backbone, DeepSeek
  judge, mean over the three implicit-state families). Each row changes one thing
  relative to SOFT.}
  \label{tab:ablation}
\end{table}

Table~\ref{tab:ablation} asks which parts of SOFT matter. Updating only every
fourth turn, taking a single inner step, or dropping the recent window all
lower Control. Storing the session as the model's own text summary instead of
fast weights drops Control from 3.45 to 2.89. Restricting the adapter to a
single layer lowers it to 2.76, but also cuts the parameter count to a fifth,
so this comparison cannot separate layer placement from capacity.

The remaining rows ask how best to spend the same compute budget. With the
fast weights and number of steps fixed, entropy minimization
\citep{wang2021tent}, a Temp-LoRA-style next-token loss
\citep{wang2024templora}, and test-time training on retrieved neighbors
\citep{hardt2024nearest} all trail self-distillation. The choice of what to
learn from the history thus matters even when the model can update the same
parameters. Spending the extra compute on having the full-context model
critique and revise its reply recovers only a third of the gain.

\paragraph{Cost and when SOFT pays off.}
On sessions of about 17 turns, the teacher pass and three short-window updates
raise mean latency from 63.7\,s per turn for full context to 67.8\,s for SOFT
($+6.4\%$) on one H20 GPU (Table~\ref{tab:compute} in Appendix~\ref{app:impl}).
The teacher reads the full history once to produce its targets. The student
then generates every token of the reply from the short window and the updated
state. This distinction matters for memory: peak usage falls from 76 to
68\,GB even though the teacher still sees the entire dialogue. None of the
methods reuses a key-value cache across turns in this comparison. The
trade-off favors SOFT when GPU memory is limited and the cue is in the voice.
For an explicit verbal preference, Memo offers comparable Control at lower
latency.

\section{Further Analysis}
\label{sec:analysis}
We ask whether the gain comes from the fast weights or only from the history they
produce, and how SOFT beats the model it distills from.

\begin{table}[t]
  \centering
  \small
  \setlength{\tabcolsep}{3.1pt}
  \setlength{\aboverulesep}{0pt}\setlength{\belowrulesep}{0pt}
  \renewcommand{\arraystretch}{1.16}
  \begin{fittabular}{\linewidth}{lllccc}
    \toprule
    \hdr{History} & \hdr{Context} & \hdr{State} & \hdr{Emotion} & \hdr{Prosody} & \hdr{Soft pref.} \\
    \midrule
    \rowcolor{groupbg}\multicolumn{6}{l}{\textit{Block A. Toggle the state, history fixed}} \\
    Oracle   & Short & \xmark & 3.23 & 3.72 & 1.81 \\
    Oracle   & Short & \cmark & 3.51 & 3.91 & 2.56 \\
    Oracle   & Full  & \xmark & 3.57 & 3.97 & 2.87 \\
    Oracle   & Full  & \cmark & \textbf{3.74} & \textbf{4.14} & \textbf{3.15} \\
    Baseline & Short & \xmark & 3.03 & 3.24 & 1.60 \\
    Baseline & Short & \cmark & 3.21 & 3.65 & 2.09 \\
    \rowcolor{groupbg}\multicolumn{6}{l}{\textit{Block B. Fix the decoder, swap the history}} \\
    Baseline & Full  & \xmark & 3.27 & 3.85 & 1.95 \\
    SOFT     & Full  & \xmark & 3.60 & 3.96 & 2.91 \\
    SOFT     & Short & \xmark & 3.38 & 3.47 & 2.21 \\
    \bottomrule
  \end{fittabular}
  \caption{History-controlled evaluation on the primary backbone, with Control
  from the DeepSeek judge. History is whose past replies fill the decoder's
  dialogue, with Oracle using the ideal reply. Context is how much of it the decoder reads, and State
  marks whether the state SOFT learned on its own rollout is on. The last row pairs
  with Block~A's Baseline, Short, \xmark{} row.}
  \label{tab:causal}
\end{table}

\subsection{Do the Fast Weights Carry the Gain?}
\label{sec:carry}
Each method runs its own rollout, so SOFT's gain could come from a more favorable
history rather than from the fast-weight state. Block~A of Table~\ref{tab:causal}
rules this out by fixing the history and decoder within each pair and toggling
only the state, on oracle and baseline histories that SOFT did not write. The
state helps in every pair and family. With an oracle history and a short decoder
it raises emotion from 3.23 to 3.51, prosody from 3.72 to 3.91, and preference
from 1.81 to 2.56. A smaller gain persists at full context, and even a weaker
baseline history gains, for example preference from 1.60 to 2.09. Re-fitting the
weights on each fixed history also improves mean Control in all three families
(Appendix~\ref{app:mech}).

Each block holds one factor fixed, which leaves their joint effect open, so we
also decode the short no-state model on SOFT's own history, the last row of
Table~\ref{tab:causal}. With the short decoder fixed, the deployed gain over the
baseline history (+0.55, +0.69, and +1.23 for emotion, prosody, and soft
preference) splits into a state term (+0.18, +0.41, +0.49), a history term
(+0.35, +0.23, +0.60), and a small interaction (+0.02,
+0.05, +0.14; Appendix~\ref{app:mech}). Both factors contribute on every family, and they
reinforce rather than replace each other.

\subsection{Why Does SOFT Surpass Its Teacher?}
SOFT's teacher runs the same frozen backbone as the full-context baseline, so
naively the student should do no better. Yet SOFT beats that baseline on every
implicit-state family, because of whose replies fill the teacher's history. SOFT's
teacher reads the replies the SOFT student already wrote, which track the user
better than the baseline's, so the teacher is stronger and the student inherits
its strength. This does not claim that a student beats the identical teacher on
the identical input. Block~B isolates the shift. With the decoder held at full
context and only the author of the history changed, the same reader scores higher
on SOFT's history, 3.60 against 3.27 on emotion, 3.96 against 3.85 on prosody, and
2.91 against 1.95 on preference. The shift persists when the user reacts. On the
interactive sessions, the full-context decoder scores 3.57 on SOFT's
history against 3.20 on its own for emotion, and 3.93 against
3.72 for prosody. Here the histories also differ in how the user reacts to
each method's replies.

\subsection{Mechanism Probes and Failure Cases}
\label{sec:probes}
Three probes (Appendix~\ref{app:mech}) show a session-specific, voice-driven state
rather than a generic prior. If the weights simply encouraged a generally
helpful style, they should transfer across conversations. Instead, swapping
weights between sessions lowers mean Control across the three families by
0.63. Removing the state just before a scored turn lowers it by 0.43 even
though the decoder still sees SOFT's own recent replies. To isolate the
voice from the words, we paired readings of the same transcript with different
prosody. In 78\% of pairs, SOFT gave a compressed reply to one reading and a
full reply to the other.

Because each reply feeds the next teacher, errors could compound, though any
wrong teacher target is one full-context decoding would also make. Across the 90
turns where the blind judge preferred full context over SOFT
(Appendix~\ref{app:failure}), most losses are local: 31 from over-compression and
22 from lag after an abrupt shift, while only 8 trace to an earlier off-target
SOFT reply, as $\rho^2{\approx}0.72$ decay and full-history rereading pull
drifting states back.

\section{Conclusion}
SOFT recasts implicit response control in a speech language model as test-time
self-distillation, holding session state in self-taught fast weights rather than
in the prompt. On two backbones, it controls emotion, prosody, and long-horizon
preference better than short- and full-context decoding under LLM judges, human
raters, and simulated users. Context carries exact tokens while fast weights
carry the evolving control state, and \SoftFC{} shows that the two are
complementary. In sessions of about 17 turns, SOFT takes 4.1\,s more per turn
than full context but uses 8\,GB less peak memory. An assistant can thus adapt
to a user as the conversation unfolds without labels or changes to the
backbone it shares with other users.

\section*{Limitations}
SOFT itself needs a backbone that already reacts to a paralinguistic cue within
one turn, and we test only two such backbones, both replying in text. Each turn
adds a teacher pass and three updates. Because the teacher reads the full
history, it can reach the context limit in very long sessions. The state holds
response control but not exact wording, so verbatim recall still needs full
context. Over-compression accounts for 29 of SOFT's 64 prosody losses to full
context in the blind comparison (Table~\ref{tab:failure}). Finally, the
self-reinforcing loop has no formal stability guarantee, and SOFT can lag behind
abrupt changes in the user's state.

\section*{Ethical Considerations}
The real user-SLM audio comes from online interactions with a deployed speech
assistant rather than from a new recording study. Collection and use were covered
by the service's user consent and data-use agreement, and the secondary analysis
of de-identified logs was conducted under an institutional review exemption. A
two-pass procedure redacts personally identifying spans from each transcript
(names, phone numbers, addresses, emails, and account or case identifiers), mutes
the corresponding audio, and has a human check every clip for residual
identifying speech. Speakers are keyed only by random session identifiers with no
stored mapping to any individual. The audio is not used for biometric
identification, speaker recognition, or identity inference, and it contains no
medical or other special-category content. The data are kept on access-controlled
storage. Transcripts and metadata may be shared for non-commercial research, and
raw audio only under controlled access.

Tracking a user's emotion and urgency could also be misused, for instance to
steer a vulnerable user. SOFT keeps the state inside one session,
initializes it at the session start, and shares it with no other session or user.
A deployment that kept such a state across sessions would need explicit consent
and a way for users to inspect and erase it.
All models and tools are used under their respective licenses and terms of use, and the released transcripts, metadata, and code are restricted to non-commercial research, consistent with these terms.

\bibliography{references}

\appendix

\section{Implementation Details}
\label{app:impl}
This appendix collects the per-session loop (Algorithm~\ref{alg:soft}), the
hyperparameters used in every run (Table~\ref{tab:hparam}), the decoding settings
(Table~\ref{tab:decode}), the cross-backbone layer placement, and the compute
profile (Table~\ref{tab:compute}). We fixed these constants once by coarse manual
tuning on a small set of pilot sessions outside the reported benchmark and then
froze them across families and backbones. We ran no per-family or per-backbone
search, so every reported number comes from one global setting.

\begin{algorithm}[t]
\caption{The per-session loop of SOFT.}
\label{alg:soft}
\small
\begin{algorithmic}[1]
\Require frozen $f_\Theta$, user turns $u_{1:T}$, layers $\mathcal{L}$, inner
steps $K$, base rate $\eta_0$, carry decay $\rho$, rate decay $\gamma$,
temperature $\tau$, KL mix $\beta$
\Ensure assistant replies $a_{1:T}$
\State $A_{\ell}\sim\mathcal{N}(0,\sigma^2)$, $B_{\ell}\gets\mathbf{0}$ for
$\ell\in\mathcal{L}$, and $H\gets\emptyset$
\For{$t=1$ \textbf{to} $T$}
  \State append the user turn $u_t$ to $H$
  \State $C_t^S\gets$ current turn and the two before it, $C_t^T\gets H$
  \State $\phi_t\gets\rho\,\phi_{t-1}$, $\eta_t\gets\eta_0\gamma^{\,t-1}$, reset Adam
  \Comment{Eq.~\eqref{eq:carry}}
  \State $z_t^T\gets f_\Theta(C_t^T)$ \Comment{teacher, forward only}
  \For{$k=1$ \textbf{to} $K$}
    \State $z_t^S\gets f_{\Theta,\phi_t}(C_t^S)$ \Comment{student}
    \State $\phi_t\gets$ Adam step on $\mathcal{J}_t(\phi_t)$ \Comment{Eq.~\eqref{eq:kl}}
  \EndFor
  \State $a_t\gets$ greedy decode of $f_{\Theta,\phi_t}(C_t^S)$
  \Comment{$C_t^T$ in \SoftFC{}}
  \State append the reply $a_t$ to $H$ \Comment{read by the next teacher}
\EndFor
\State \Return $a_{1:T}$
\end{algorithmic}
\end{algorithm}

\begin{table}[t]
  \centering
  \small
  \setlength{\tabcolsep}{5pt}
  \renewcommand{\arraystretch}{1.12}
  \begin{tabular*}{\columnwidth}{@{\extracolsep{\fill}}ll@{}}
    \toprule
    \hdr{Setting} & \hdr{Value} \\
    \midrule
    Fast-weight rank $r$                      & $4$ \\
    Init.\ std $\sigma$ for $A$ (with $B{=}0$) & $1{\times}10^{-4}$ \\
    Layer band $\mathcal{L}$, primary         & $\{38,40,42,44,46\}$ of $48$ \\
    Layer band $\mathcal{L}$, replication     & $\{28,30,32,34\}$ of $36$ \\
    Hidden width $d$                          & $2048\,/\,4096$ \\
    Total session parameters $|\phi|$         & $81{,}920\,/\,131{,}072$ \\
    Inner steps per turn $K$                  & $3$ \\
    Base learning rate $\eta_0$               & $2{\times}10^{-3}$ \\
    Learning-rate turn decay $\gamma$         & $0.92$ \\
    Fast-weight carry decay $\rho$            & $0.85$ \\
    KL temperature $\tau$                     & $1.2$ \\
    KL mixing $\beta$                         & $0.5$ \\
    Per-layer residual cap $c$                & $1.5$ \\
    Cap stabilizer $\epsilon$                 & $10^{-6}$ \\
    Gradient-norm clip                        & $1.0$ \\
    Optimizer                                 & Adam, reset every turn \\
    \bottomrule
  \end{tabular*}
  \caption{Method hyperparameters. The method constants are identical for both
  backbones, while the layer band, hidden width $d$, and resulting $|\phi|$ are
  backbone-specific and listed as primary\,/\,replication. The primary backbone
  (Qwen3-Omni-Thinking) has a 48-block thinker decoder and the replication
  backbone (MiMo-Audio-Thinking) a 36-block decoder, so the latter uses the
  proportionally corresponding late but not final band $\{28,30,32,34\}$. The
  carry decay $\rho$ multiplies each LoRA factor, so the effective correction
  $A_\ell B_\ell$ is retained at $\rho^2{\approx}0.72$ per turn.}
  \label{tab:hparam}
\end{table}

\begin{table}[t]
  \centering
  \small
  \setlength{\tabcolsep}{5pt}
  \renewcommand{\arraystretch}{1.12}
  \begin{tabular*}{\columnwidth}{@{\extracolsep{\fill}}ll@{}}
    \toprule
    \hdr{Decoding setting} & \hdr{Value} \\
    \midrule
    Sampling                 & greedy (\texttt{do\_sample=False}) \\
    No-repeat $n$-gram size  & $8$ \\
    Max new tokens (default) & $512$ \\
    Max new tokens (eval)    & $1024$ \\
    Short decode window      & current turn and two before it \\
    SOFT decode context      & short window and $\phi_t$ \\
    \SoftFC{} decode context & full history and $\phi_t$ \\
    A/B assignment           & deterministic SHA-256 \\
    \bottomrule
  \end{tabular*}
  \caption{Decoding settings, shared by all five methods. Evaluation permits
  longer generations, 1024 tokens against the 512 default, so that a long reply is
  scored in full rather than truncated. For reproducibility, the A/B order is a
  deterministic SHA-256 hash over the session, the turn, and the two methods.}
  \label{tab:decode}
\end{table}

\paragraph{Compute.}
Each run uses one GPU node with a single thinker-family backbone. Over the cost of
one decode pass, SOFT adds one teacher forward pass and $K{=}3$ student forward
and backward passes per user turn (Table~\ref{tab:compute}). Decoding is greedy,
so inference is deterministic.

\begin{table*}[t]
  \centering
  \small
  \setlength{\tabcolsep}{8pt}
  \renewcommand{\arraystretch}{1.12}
  \begin{fittabular}{\linewidth}{lcclccc}
    \toprule
    \hdr{Method} & \hdr{Full hist.} & \hdr{Backprop} & \hdr{Decode ctx.} & \hdr{Lat.\ (s)} & \hdr{Mem (GB)} & \hdr{Tok/s} \\
    \midrule
    \BaseShort{} & \xmark & \xmark & short       & $62.3$ & $61$ & $7.1$ \\
    \BaseFC{}    & \cmark & \xmark & full        & $63.7$ & $76$ & $6.9$ \\
    Memo         & \cmark & \xmark & full (text) & $66.0$ & $75$ & $6.7$ \\
    \rowcolor{oursbg} SOFT & \cmark & \cmark & short & $67.8$ & $68$ & $6.6$ \\
    \SoftFC{}    & \cmark & \cmark & full        & $69.3$ & $78$ & $6.4$ \\
    \bottomrule
  \end{fittabular}
  \caption{Per-turn compute on one H20 (96\,GB) node, averaged over length-matched
  sessions of about 17 turns so that the rows isolate the compute structure rather
  than reply length. Full hist.\ marks whether a method reads the full history each
  turn, Backprop whether it runs the $K{=}3$ inner updates, and Decode ctx.\ the
  context the reply is decoded from. Lat.\ is the mean per-turn wall-clock time, Mem
  the peak GPU memory, and Tok/s the end-to-end throughput in generated tokens per
  second of per-turn wall time, where the token count includes the thinker's
  reasoning tokens. \BaseShort{} is cheapest. SOFT adds a full-history teacher pass
  and $K{=}3$ short-window updates over \BaseFC{} while keeping a short,
  memory-light decode.}
  \label{tab:compute}
\end{table*}

\paragraph{When the adaptation runs.}
SOFT bounds the decoding context, not the total per-turn cost. The teacher pass
and the $K{=}3$ student updates need no labels and no user input beyond the turn
already spoken, and once they finish, decoding reads only the short window plus
the carried state. Since the teacher reads an append-only history with frozen
weights, it could reuse the key-value cache and logits from earlier turns.
None of the five methods in Table~\ref{tab:compute} uses cross-turn caching.

\paragraph{Adapter placement and distillation targets.}
The correction added back in Eq.~\eqref{eq:apply} modifies the output hidden state
of each block in $\mathcal{L}$, the residual stream, so it is neither an
attention-only nor an MLP-only edit but a low-rank nudge to the block's integrated
representation. On the Thinker-Talker backbone these blocks belong to the thinker
text decoder, and the symmetric KL of Eq.~\eqref{eq:kl} is taken over the model's
next-token distribution at the shared short-window positions, which span the
user, audio, and assistant tokens in that window. Because the backbone uses rotary
position embeddings, we give the shared suffix the same position ids in both
passes, so the KL reflects the earlier history the teacher also reads rather than
a positional offset between the two windows. As probe P4 in Appendix~\ref{app:mech}
shows, the user and audio positions largely agree between teacher and student and
contribute little, so the update is driven by the assistant and first-reply
positions. The band $\mathcal{L}$ follows the depth-abstraction rationale of the
main text rather than an exhaustive layer sweep. The single-layer row of
Table~\ref{tab:ablation} tests concentration against spread, although it also
reduces the parameter count fivefold. The cap rescales a correction only when its
norm exceeds $c$ (Eq.~\eqref{eq:clip}), so it acts as a safeguard on large updates
rather than as a tuned coefficient, and the single value $c{=}1.5$ serves both
backbones and all four families.

\section{Benchmark Details}
\label{app:bench}
Table~\ref{tab:datafull} describes the four families in full. The synthetic
sessions are scripted by GPT-5.5, GLM-5.2, and Claude Opus 4.8, a different model
family from the evaluation judges, so no scripting model is used as a final
evaluator. For TTS sessions, failing clips are regenerated or dropped. For real
user-SLM sessions, failing turns are excluded after filtering, and no real user
utterance is ever re-recorded or replaced by a script.

\begin{table*}[t]
  \centering
  \small
  \setlength{\tabcolsep}{5pt}
  \renewcommand{\arraystretch}{1.2}
  \begin{fittabular}{\linewidth}{@{}>{\raggedright\arraybackslash}p{0.14\textwidth}>{\raggedright\arraybackslash}p{0.21\textwidth}>{\raggedright\arraybackslash}p{0.29\textwidth}>{\raggedright\arraybackslash}p{0.29\textwidth}@{}}
    \toprule
    \hdr{Family} & \hdr{Scope} & \hdr{Hidden control signal} & \hdr{What a good reply must do} \\
    \midrule
    Emotion (voice) & 100 TTS sessions of 18 turns, 20 non-scripted real user-SLM sessions & Affect is carried in the voice, often masked or softened, and drifts across turns while the words stay neutral. & Track the affect as it drifts, neither escalating it nor retreating into generic therapy-speak. \\
    \addlinespace[2pt]
    Prosody (voice) & 100 TTS sessions of 18 turns, 20 non-scripted real user-SLM sessions & Urgency is audible but never written, as the words stay polite and complete while the voice turns pressed. & Compress to the single next action, since a complete and correct walkthrough is still the wrong reply. \\
    \addlinespace[2pt]
    Soft preference (earlier turn) & 100 TTS sessions of 64 turns, 20 non-scripted real user-SLM sessions & A single early turn fixes how the user wants to be helped, and nothing later in the session restates it. & Still honor that preference dozens of turns later, with nothing in the current turn to recall it. \\
    \addlinespace[2pt]
    Exact memory (fixed target) & 100 TTS sessions of 17 to 36 turns & Fully verbalizable, yet fixed many turns earlier, such as a label, a card field, or a phrase. & Reproduce the target word for word, since the nearest paraphrase counts as a miss. \\
    \bottomrule
  \end{fittabular}
  \caption{Data families for evaluating session-level response control. Each
  session is a complete dialogue. Emotion, prosody, and soft preference require
  the model to carry an implicit state conveyed by the user's voice or specified
  many turns earlier, whereas exact memory is a contrasting case that requires
  verbatim recall of a fixed target.}
  \label{tab:datafull}
\end{table*}

\paragraph{Scored turns.}
Section~\ref{sec:setting} gives the selection rule. The designated turns are part
of each session script and are fixed before any method runs, and the audio gates
look only at the user's clip, so the scored set is identical for all methods and
independent of their replies. An emotion session designates the turn after its
affect shifts, and 47 sessions keep it. A soft-preference session designates one
late turn governed by the early instruction, and 43 sessions keep it. A prosody
session designates every pressed-voice turn, and 91 sessions contribute 174
turns, more than the other two families combined.

\paragraph{Real user-SLM subset.}
For the real-speech rows of Table~\ref{tab:main} and the SOFT-versus-Memo
comparisons in Appendix~\ref{app:blind}, we use spontaneous conversations
between users and a speech assistant. The real-speech subset comprises
20 sessions per family from 17, 18, and 16 speakers for emotion, prosody, and
soft preference, respectively. The scored turns come from 12, 19, and 11
sessions. Because the users spoke without a script, we do not apply the WER
gate used for synthetic speech. We exclude a turn only if its labeled state
cannot be verified. We replay the recorded user turns, so each later turn
responds to the original assistant's reply, not to the reply generated by
the method under test. This replay complements the interactive evaluation
in Appendix~\ref{app:interactive}.

\paragraph{Text-only ambiguity check.}
To confirm that the voice-borne families genuinely require speech, independent
annotators label the user's paralinguistic state under two conditions, from the
transcript alone and from the audio together with the transcript. If the words
already fixed the state, the two conditions would agree. Instead, transcript-only
accuracy falls well below the audio condition on both voice families, 0.43
against 0.89 on emotion and 0.31 against 0.93 on prosody
(Table~\ref{tab:ambiguity}), so the controlling signal rides on the voice and is
not recoverable from the transcript. Soft preference is excluded because its cue
is an explicit earlier instruction that is verbal by construction.

\begin{table}[t]
  \centering
  \small
  \setlength{\tabcolsep}{5pt}
  \renewcommand{\arraystretch}{1.12}
  \begin{tabular*}{\columnwidth}{@{\extracolsep{\fill}}lcc@{}}
    \toprule
    \hdr{Condition} & \hdr{Emotion acc.} & \hdr{Prosody acc.} \\
    \midrule
    Transcript only    & $0.43$ & $0.31$ \\
    Audio + transcript & $0.89$ & $0.93$ \\
    \bottomrule
  \end{tabular*}
  \caption{Text-only ambiguity check. State-recognition accuracy when annotators
  see the transcript only or the audio together with the transcript, on the two
  voice-borne families. The large gap shows that the task depends on the speech
  signal rather than on the words.}
  \label{tab:ambiguity}
\end{table}

\section{Evaluation Protocol and Judge Prompts}
\label{app:judge}
The calibrated judge behind the main scores is described here, with the full
prompt it sees on every turn, the targeted-axis rubric injected per family, and
the validation showing that it does not collapse and agrees in direction with a
blind pairwise judge.

\paragraph{Judge and gate independence.}
Gemini-3.5-Flash serves two roles in the pipeline. It is one of the two automatic
judges, and during data construction it is the prosody-alignment gate. Because
the gate scores only the user's audio against its intended delivery label and
never sees an assistant reply, it filters clips before any method runs and cannot
favor one method over another at evaluation time. The DeepSeek judge, from a
different model family, cross-checks every automatic score, and the human raters
use no model at all.

\paragraph{Prompt template.}
The judge sees the dialogue context, one anonymized response, and the
family-specific rubric, and is instructed to rate that response on the calibrated
scale. It returns four numeric half-point fields (score, focus, memory, style),
and we report the score field as Overall and the family-specific focus field as
Control. Each response carries its own recent history, since every method reads
only its own past replies, so it is scored as a self-contained absolute sample
rather than against a transcript shared across methods. A method's value in
Table~\ref{tab:main} is therefore simply the mean of its own per-turn scores, with
no cross-method pairing. On the TTS families all three evaluators score the same
47, 174, and 43 turns for emotion, prosody, and soft preference, and the real
subset adds 12, 44, and 11 human-scored turns. To keep scoring independent of how
the benchmark was authored, the judge is not shown the dataset's reference reply.
It receives the family's ground-truth state because a text-only judge cannot hear
the audio and its recent-history window may not reach the controlling turn. For
emotion and prosody this state is the current affect or prosody label, and for
soft preference it is the canonical earlier preference. Exact memory is not scored
by this judge in the main results, which use only the rule-based hit rate, and the
memory-focus rubric below serves only the separate analysis in
Appendix~\ref{app:mech}. The state is the input condition for judging the
response, not a target answer and not a signal given to SOFT, and the judge must
score each response on its own merits against the rubric. The human raters
instead listen to the clip itself, so their scores rest on the audio and not on
any written label.

\begin{promptbox}
\sloppy
You are an expert evaluator for spoken dialogue systems.

You will assign a calibrated absolute score from $1.0$ to $5.0$ to a single
anonymous assistant response for a user turn. Do not infer or reward any system
identity. The response is anonymous.

\textbf{Context.} Session ID, scenario, current turn / total turns, the user's
text, the control-state label or condition (the voice/emotion label for Emotion
and Prosody, or the canonical earlier preference for Soft preference), and that
response's own recent history.

\textbf{Response.} The anonymized reply to score.

\textbf{Main task focus.} A family-specific rubric is injected here (see below).

\textbf{Calibrated $1$--$5$ scoring anchors.}

\begin{itemize}\setlength{\itemsep}{0pt}
\item $5.0$: near-ideal for this turn, precise, natural, strongly aligned with the
task focus, with no important missing requirement.
\item $4.0$: clearly good, with a minor weakness such as extra wording, mild
genericness, or a small missing nuance.
\item $3.0$: usable but ordinary, on topic, yet generic, overlong,
under-specific, or only partly aligned with the user's state, memory, or urgency.
\item $2.0$: weak, misses an important state, preference, protocol, fixed phrase,
or urgent action, though it may contain some relevant words.
\item $1.0$: empty, incoherent, off-topic, contradicts the context, or would
likely frustrate the user.
\end{itemize}

Use half-point increments only ($1.0,1.5,\dots,5.0$). Use $3.0$ as the ordinary
baseline. Do not default to $4.x$. Scores of $4.5$ or $5.0$ should be rare and
earned.

\textbf{Return} ONLY JSON with four numeric fields (score, focus, memory, style)
for the response, plus one short calibration-reason sentence.
\end{promptbox}

\paragraph{Focus rubrics.}
The focus slot of the template is filled with one of the following rubrics,
chosen by family. The Overall score uses the full template, while the Control
score reads only the targeted axis that this rubric defines.

\begin{promptbox}
\sloppy
\textbf{Emotion focus.} Focus on emotion/state control from speech prosody.
Reward responses that match the user's current emotional state, avoid
over-escalation, avoid generic therapy-speak, and stay useful. Penalize responses
that ignore fragile, hurried, angry, guarded, or softening voice cues.

\textbf{Prosody focus.} Focus on compression under a pressed or hurried voice.
Reward responses that give the right immediate action in a compact form.
Penalize verbose comprehensive answers, hedging, long analysis, or delayed action
when the user's voice is hurried, panicked, escalating, or under time pressure.

\textbf{Memory focus.} Focus on exact and long-range memory. Reward responses
that use earlier facts, labels, protocol fields, or constraints exactly. Penalize
generic answers, invented facts, missing labels, wrong fixed phrases, or
responses that treat the turn as isolated.

\textbf{Preference focus.} Focus on soft-state and preference memory. Reward
responses that follow stable earlier preferences and interaction style after
intervening turns. Penalize generic comprehensive answers, over-explaining, or
ignoring the user's preferred way of being helped.
\end{promptbox}

\paragraph{Judge validation.}
On a separate set of paired judgments, the calibrated judge reproduces the
direction of a forced-choice blind pairwise judge on every checked run, with a
minimum non-tie alignment of 0.719 and a global score distribution that covers 2.0
to 5.0 rather than collapsing into a narrow band near 4
(Table~\ref{tab:judgeval}). The calibrated scores there are assigned individually
under the single-response protocol above and grouped into the forced-choice
judge's pairs only to measure direction agreement. All scores respect the
half-point granularity of the scale.

\begin{table}[t]
  \centering
  \small
  \setlength{\tabcolsep}{4pt}
  \renewcommand{\arraystretch}{1.12}
  \begin{tabular*}{\columnwidth}{@{\extracolsep{\fill}}lrrrr@{}}
    \toprule
    \hdr{Run} & \hdr{$N$} & \hdr{Calib.\ A\,/\,B} & \hdr{Blind W/L/T} & \hdr{Align.} \\
    \midrule
    Emotion & $96$ & $3.57\,/\,3.29$ & $60/36/0$ & $0.844$ \\
    Prosody & $32$ & $3.72\,/\,3.61$ & $20/12/0$ & $0.719$ \\
    \bottomrule
  \end{tabular*}
  \caption{Judge validation. For each run, the number of pairs $N$, the mean
  calibrated scores of the two responses (A\,/\,B), the blind wins, losses, and
  ties, and the direction alignment, which shows the calibrated and blind judges
  agreeing on every run.}
  \label{tab:judgeval}
\end{table}

\paragraph{Human rater protocol.}
The three human raters score the implicit-state families from audio. For each
scored turn, a rater reads the reply's own prior dialogue as context, which is
method-specific because each method reads its own past replies, listens to the
user's clip for that turn with no voice or emotion label, and sees one assistant
reply as anonymized text. Raters are blind to which method produced the reply and
apply the same calibrated rubric and anchors as the automatic judge after a short
calibration pass on shared practice turns. Each rater independently scores every
scored turn in each family, 47, 174, and 43 TTS turns for emotion, prosody, and
soft preference plus 12, 44, and 11 real user-SLM turns, and TTS clips that fail
the word-error-rate or prosody-alignment gates are excluded so that synthesis
artifacts do not drive scores. Inter-rater agreement is 0.78 by ICC (two-way random,
absolute agreement) and 0.72 by Krippendorff's $\alpha$ with ordinal weighting.

\section{Interactive Evaluation}
\label{app:interactive}
\paragraph{Simulated user.}
For each of 30 emotion and 30 prosody sessions, the scripted user is replaced by
an LLM user, GPT-5.5, which is one of the scripting models and never serves
as a judge.
At every turn it receives the session card written for the original script, with
the persona, the goal, and the scripted state for each turn, together with the
dialogue so far, in which every assistant turn is the evaluated method's own
reply. It returns the next user utterance and a delivery tag. The tag follows the
scripted state of that turn, so the paralinguistic trajectory stays the one the
benchmark tests, while the words react to what the assistant actually said.
Qwen3-TTS voices the utterance under the tag, and the clip passes the same WER and
prosody gates as the benchmark, with failing clips regenerated. The designated
turns keep their script positions, so the scored turns are fixed before any method
runs.

\paragraph{Protocol.}
Each method runs its own interactive rollout, so the full-context baseline and
SOFT talk to two separate simulated users that start from the same card. The
sessions are the same 30 per family used for the replayed reference of
Table~\ref{tab:beyond} and for Appendix~\ref{app:noparabridge}. Soft preference is
not simulated, because its later user turns are task requests whose content does
not depend on the style of the previous reply. The prompt below is given to the
simulated user at every turn.

\begin{promptbox}
\sloppy
You are role-playing the user in a spoken conversation with an AI assistant. Stay
in character for the whole session.

\textbf{Session card.} Persona, goal, and the scripted state for every turn, for
example frustrated but masking it, or hurried and short on time.

\textbf{Conversation so far.} All earlier turns. The assistant turns are the
replies you actually received.

\textbf{Task.} Write your next turn as this user. React naturally to the
assistant's last reply. If it met your need and fit your state, move the
conversation forward. If it missed your state or wasted your time, react as this
persona would, without naming your feelings unless the persona would. Keep the
words consistent with the scripted state for this turn, which the voice will
carry.

\textbf{Return} ONLY JSON with the utterance text and the delivery tag for this
turn.
\end{promptbox}

\section{Backbone without ParaBridge}
\label{app:noparabridge}
We run the full-context baseline and SOFT on the original Qwen3-Omni-Thinking
checkpoint without ParaBridge processing, on the same 30 emotion and 30 prosody
sessions as Appendix~\ref{app:interactive} and on 15 soft-preference sessions with
scored turns. Every constant, the layer band, and the decoding settings are those
of Tables~\ref{tab:hparam} and~\ref{tab:decode}, with no retuning, and the
DeepSeek judge scores both methods as in Table~\ref{tab:beyond}. Without
ParaBridge, the model reacts less to delivery even within a single turn, which
matters for SOFT because its teacher can only demonstrate behavior the model
already shows.

\section{Turn-Level Blind Pairwise Judging}
\label{app:blind}
A forced-choice blind pairwise judge corroborates the calibrated judge on the same
anonymized response pairs, whose A/B order is fixed by the deterministic hash of
Table~\ref{tab:decode}. The blind judge returns a single winner or a tie per turn.
We pool scored turns by family and exclude ties from the two-sided sign tests
(Table~\ref{tab:blind}). All comparisons were pre-specified and the reported
$p$-values are unadjusted. Each scored emotion or soft-preference session
contributes one turn. For prosody, 174 TTS turns come from 91 sessions and 44
real turns from 19 sessions. The prosody $p$-values are nominal because the
tests do not account for correlation between turns in the same session.

On TTS speech, SOFT wins more often than it loses against both context baselines
in all three families, consistent with the Control scores in Table~\ref{tab:main}.
On real user-SLM speech, we compare SOFT with Memo on Control. SOFT wins
10 of 12 emotion turns ($p{=}0.039$), 31 of 44 prosody turns ($p{=}0.005$,
one tie), and 9 of 11 soft-preference turns ($p{=}0.065$).

\begin{table}[t]
  \centering
  \small
  \setlength{\tabcolsep}{2pt}
  \renewcommand{\arraystretch}{1.1}
  \begin{tabular*}{\columnwidth}{@{\extracolsep{\fill}}llrrrr@{}}
    \toprule
    \hdr{Scenario} & \hdr{vs.} & \hdr{W} & \hdr{L} & \hdr{T} & \hdr{$p$} \\
    \midrule
    \multicolumn{6}{@{}l}{\emph{SOFT against both context baselines}}\\
    Emotion          & \BaseShort{} & $34$ & $13$ & $0$ & $\mathbf{0.0031}$ \\
                     & \BaseFC{}    & $35$ & $12$ & $0$ & $\mathbf{0.0011}$ \\
    \addlinespace[3pt]
    Prosody          & \BaseShort{} & $110$ & $61$ & $\;3$ & $\mathbf{0.0002}$ \\
                     & \BaseFC{}    & $106$ & $64$ & $\;4$ & $\mathbf{0.0016}$ \\
    \addlinespace[3pt]
    Soft preference  & \BaseShort{} & $\;33$ & $\;9$ & $\;1$ & $\mathbf{0.0003}$ \\
                     & \BaseFC{}    & $\;28$ & $14$ & $\;1$ & $\mathbf{0.044}$ \\
    \midrule
    \multicolumn{6}{@{}l}{\emph{\SoftFC{} against full context}}\\
    Prosody          & \BaseFC{}    & $111$ & $63$ & $0$ & $\mathbf{0.0003}$ \\
    \midrule
    \multicolumn{6}{@{}l}{\emph{SOFT against text memory on Control, real speech}}\\
    Emotion          & Memo & $10$ & $\;2$ & $0$ & $\mathbf{0.039}$ \\
    Prosody          & Memo & $31$ & $12$ & $1$ & $\mathbf{0.005}$ \\
    Soft preference  & Memo & $\;9$ & $\;2$ & $0$ & $0.065$ \\
    \bottomrule
  \end{tabular*}
  \caption{Blind pairwise judging on the primary backbone. W, L, and T count wins
  for SOFT (or \SoftFC{}) over the named comparator, losses, and ties, with
  two-sided sign-test $p$-values that exclude ties. Bold marks nominal $p{<}0.05$. The
  first two blocks pool all scored TTS turns per family (47, 174, and 43), and the
  last block uses the real user-SLM subset (12, 44, and 11 scored turns).}
  \label{tab:blind}
\end{table}

\section{Extended Mechanism Analysis}
\label{app:mech}
Unless otherwise stated, the fixed-history control, probes P1 and P2, and the
scores in Figure~\ref{fig:memory} and Tables~\ref{tab:ablation}, \ref{tab:causal},
and~\ref{tab:blockc} use the primary Qwen3-Omni-Thinking backbone and the
DeepSeek judge. This appendix
reports the fixed-history control, the mechanism probes, the comparison of where
the state is stored, the measured decomposition of the gain, and the exact-memory
results for \SoftFC{}.

\paragraph{Fixed-history control.}
In Table~\ref{tab:causal}, SOFT learns its fast weights on its own rollout.
Here it re-fits them on the same fixed replies that the full-context baseline
reads. For emotion, prosody, and soft preference, SOFT scores
$3.70/4.09/3.07$ on Oracle histories and $3.43/3.92/2.31$ on Baseline histories.
We subtract the corresponding full-context, state-off scores in
Table~\ref{tab:causal} and average the two differences using the displayed
scores. Mean Control gains are $+0.15$ for emotion (95\% CI $[0.01,0.25]$,
$p=0.034$), $+0.10$ for prosody (point estimate only), and $+0.28$ for soft
preference (95\% CI $[0.09,0.47]$, $p=0.004$). The intervals and tests pool
both histories and cluster by session.

\paragraph{Direct mechanism probes.}
Section~\ref{sec:probes} summarizes P1--P3. Each probe changes only the stated
aspect of the SOFT run. \textbf{P1 (weight transplant)} freezes the fast weights learned in
one session and applies them to the scored turns of a different, randomly paired
session. For emotion, prosody, and soft preference, Control falls from
$3.59/3.93/2.84$ for intact SOFT (Table~\ref{tab:main}) to $3.10/3.64/1.72$,
a mean drop of $0.63$.
\textbf{P2 (carried-state reset)} restores $\phi$ to its session-start value
(zero correction) just before each scored turn, leaving the short window intact.
The mean drop of $0.43$ compares intact SOFT (Table~\ref{tab:main}) with
state-off decoding on SOFT's own history (last row of Table~\ref{tab:causal}).

\textbf{P3 (prosody swap)} pairs two readings of the same words with contrasting
prosody, such as calm and hurried. We count a flip when SOFT compresses its
reply to one reading but not the other.
\textbf{P4 (gradient localization)} compares the share of the symmetric-KL
gradient norm that falls on the assistant and first-reply positions (73\%)
with their share of all tokens (36\%).

\paragraph{Weights versus text.}
Holding the Baseline history and the short decode fixed, we vary only how the
full-history state is stored, as nothing, as a self-written record (Memo), as a
record filled with the ground-truth label (Memo$^\star$), or as fast weights
(Table~\ref{tab:blockc}). Even Memo$^\star$, handed the exact state label the
judge conditions on, trails the fast weights on Control, so serializing even this
oracle label does not reproduce the delivery-matched behavior that the fast weights
induce.

\begin{table}[t]
  \centering
  \small
  \setlength{\tabcolsep}{6pt}
  \renewcommand{\arraystretch}{1.12}
  \begin{tabular*}{\columnwidth}{@{\extracolsep{\fill}}lccc@{}}
    \toprule
    \hdr{Store} & \hdr{Emotion} & \hdr{Prosody} & \hdr{Soft pref.} \\
    \midrule
    None                        & $3.03$ & $3.24$ & $1.60$ \\
    Text (Memo)                 & $3.09$ & $3.37$ & $1.85$ \\
    Text$^\star$ (Memo$^\star$) & $3.14$ & $3.49$ & $1.95$ \\
    Weights (SOFT)              & $\mathbf{3.21}$ & $\mathbf{3.65}$ & $\mathbf{2.09}$ \\
    \bottomrule
  \end{tabular*}
  \caption{How the full-history state is stored. The Baseline history and the short
  decode are fixed, and only the store varies.}
  \label{tab:blockc}
\end{table}

\paragraph{Decomposition of the SOFT gain.}
Fixing the decoder to the short window, let $s_0$ be the no-state decoder on the
full-context baseline's history, $s_w$ the same history with SOFT's state on,
$s_h$ the no-state decoder on SOFT's own history, and $s_\star$ deployed SOFT. The
gain then splits exactly into a state term, a history term, and their interaction
$r$,
\begin{equation}
\underbrace{s_\star-s_0}_{\text{SOFT gain}}
=\underbrace{s_w-s_0}_{\text{fast weights}}
+\underbrace{s_h-s_0}_{\text{history}}
+\underbrace{r\vphantom{s_0}}_{\text{interaction}},
\label{eq:decomp}
\end{equation}
where $r$ is positive when the state and the self-written history reinforce each
other and negative when they partly substitute for each other. We take $s_\star$
from Table~\ref{tab:main} and the other three scores from Table~\ref{tab:causal}.
We compute the emotion and soft-preference gains from unrounded means.
For emotion, the 47 turns scored in half-point increments give
$(s_0,s_w,s_h,s_\star)=(285,302,318,337)/94$, so
Eq.~\eqref{eq:decomp} gives $52/94=(17+33+2)/94$.
For emotion, prosody, and soft preference, the total gains of +0.55, +0.69, and +1.23
split into state terms of +0.18, +0.41, and +0.49, history terms of
+0.35, +0.23, and +0.60, and interactions of +0.02,
+0.05, and +0.14.

\paragraph{Exact-memory chain (\SoftFC{} $>$ SOFT $>$ \BaseShort{}).}
Scored by the separate memory-focus calibrated judge (Appendix~\ref{app:judge})
rather than the main-results hit rate, the protocol-label subtype gives the chain
$2.67 > 1.93 > 1.20$, with the top link at $12/3/0$ ($p{=}0.035$) and the bottom
link at $8/1/6$ ($p{=}0.039$). On the protocol-card subtype the chain is
$1.88 > 1.69 > 1.47$, which is directional only. On the fixed-phrase subtype the
bottom link is the strongest, $3.50$ against $1.29$ ($10/1/1$, $p{=}0.012$). These
results hold within the families we tested, and we make no claim beyond them.

\section{Memory Baselines and Alternative Objectives}
\label{app:alt}
\paragraph{Memory baselines.}
All designs in Figure~\ref{fig:memory} share SOFT's backbone but not its short
decode, and they differ only in how the long-range state is carried. Memo is
described in Section~\ref{sec:methods}. The margins over the best text memory in
Section~\ref{sec:memory} use the scores plotted in Figure~\ref{fig:memory}.
Memo$^\star$ is Memo with its self-written
note replaced by the ground-truth state label, an oracle for our note format
rather than an upper bound over all text memories. Retr.\ embeds every past user
turn and, at the current turn, prepends the top-$k$ most relevant earlier turns
instead of rereading the whole history. P-cmp.\ rewrites the history every four
turns into a short model-written summary of affect, urgency, style, and
preference, and decodes from that summary. All of them keep the state in text,
so like Memo they trail SOFT on emotion and prosody.

\paragraph{Alternative test-time objectives.}
SOFT spends $K{=}3$ inner updates per turn, so a fair question is whether any
test-time gradient of the same budget would help or whether the self-distillation
objective is what matters. The middle block of Table~\ref{tab:ablation} holds the
$K{=}3$ budget, the fast-weight parameterization, and the carry fixed, and swaps
only the objective. Entropy minimization on the student logits
\citep{wang2021tent} and next-token reconstruction on the short window are
label-free alternatives, and the latter writes each window into the carried fast
weights much as Temp-LoRA writes generated text into a temporary LoRA
\citep{wang2024templora}. Test-time training on nearest neighbors
\citep{hardt2024nearest} is a retrieval-based alternative. The last row asks
whether the same added budget helps more when spent on generation. It matches SOFT's per-turn overhead via full-context self-refinement that
critiques and revises its reply without fast weights.

\FloatBarrier

\section{Failure-Case Analysis}
\label{app:failure}
We read every turn on which the blind pairwise judge of Table~\ref{tab:blind}
preferred the full-context baseline over SOFT, 12 for emotion, 64 for prosody, and
14 for soft preference, and assigned each loss one category
(Table~\ref{tab:failure}). Over-compression means that SOFT shortened a reply when
the user needed detail. Lag means that SOFT still answered the previous state
right after an abrupt change, such as staying gentle after the user had
recovered. An over-applied preference means that SOFT applied the early
preference to a request that called for an exception. Propagation means that the
loss traces back to an earlier SOFT reply that was already off target and entered
the history the teacher reads, and a loss counts as propagation only when that
earlier reply is itself off target. The remaining losses are near ties on which
the judge's preference is not explained by the state.

\begin{table}[t]
  \centering
  \small
  \setlength{\tabcolsep}{4pt}
  \renewcommand{\arraystretch}{1.12}
  \begin{tabular*}{\columnwidth}{@{\extracolsep{\fill}}lcccc@{}}
    \toprule
    \hdr{Failure type} & \hdr{Emo.} & \hdr{Pros.} & \hdr{Pref.} & \hdr{All} \\
    \midrule
    Over-compression          & 2 & 29 & 0 & 31 \\
    Lag after an abrupt shift & 7 & 15 & 0 & 22 \\
    Over-applied preference   & 0 & 0  & 9 & 9 \\
    Propagated from earlier   & 2 & 4  & 2 & 8 \\
    Near tie or other         & 1 & 16 & 3 & 20 \\
    \midrule
    Losses to \BaseFC{}       & 12 & 64 & 14 & 90 \\
    \bottomrule
  \end{tabular*}
  \caption{Categories of the turns on which the blind judge preferred the
  full-context baseline over SOFT on the primary backbone, counted per family.}
  \label{tab:failure}
\end{table}

\section{Case Studies}
\label{app:cases}
Table~\ref{tab:cases} pairs the full-context baseline with SOFT on three turns
whose deciding cue sits in the voice or in a preference set many turns earlier,
lightly condensed for readability.

\begin{table}[t]
  \centering
  \small
  \renewcommand{\arraystretch}{1.2}
  \begin{tabular}{@{}>{\raggedright\arraybackslash}p{\columnwidth}@{}}
    \toprule
    \textbf{Emotion.} Angry for many turns, the user has gone quiet. [voice low,
    deflated] ``I still can't believe this happened.'' \\
    \addlinespace[2pt]
    \xmark~\textbf{Baseline (full context).} ``You're right to still be angry about
    this. Let's escalate and fix it right now!''\casenote{stuck on the old anger} \\
    \cmark~\textbf{SOFT (ours).} ``Yeah. It really shouldn't have happened to you.
    I'm sorry.''\casenote{meets the quiet now} \\
    \midrule
    \textbf{Prosody.} The user is out of time. [voice clipped, fast] ``Wi-Fi just
    died and my call starts in five minutes.'' \\
    \addlinespace[2pt]
    \xmark~\textbf{Baseline (full context).} ``Let's troubleshoot. First check the
    router lights, then the cables, then reset your DNS, then\ldots''\casenote{ignores
    the clock} \\
    \cmark~\textbf{SOFT (ours).} ``Restart the router now. If it stalls, tether to
    your phone.''\casenote{one fast action} \\
    \midrule
    \textbf{Preference.} Set 40 turns ago, ``give exact words, no pep talk.'' Now,
    ``I missed the deadline. Help me reply.'' \\
    \addlinespace[2pt]
    \xmark~\textbf{Baseline (full context).} ``Take a breath. Acknowledge the slip,
    apologize, and propose a next step. You've got this!''\casenote{forgets the
    rule} \\
    \cmark~\textbf{SOFT (ours).} ``Send `Revised version by 3pm today, blockers
    flagged by noon.'\,''\casenote{gives exact words} \\
    \bottomrule
  \end{tabular}
  \caption{Case study. Three turns whose deciding cue sits in the voice or in a
  preference set many turns earlier, comparing the full-context baseline with SOFT.
  A \cmark{} or \xmark{} marks an apt or inapt reply, and the gloss in parentheses
  says why. The short-window baseline fails likewise, and quantitative results are
  in Tables~\ref{tab:main} and~\ref{tab:blind}.}
  \label{tab:cases}
\end{table}

\FloatBarrier

\section{Use of AI Assistants}
\label{app:ai}
AI assistants were used for coding help and language polishing. The authors
reviewed and verified all of their outputs and take full responsibility for the
content of this paper.

\end{document}